\documentclass[10pt,twocolumn,letterpaper]{article}

\makeatletter
\def\@fnsymbol#1{\ensuremath{\ifcase#1\or \dagger\or \ddagger\or
   \mathsection\or \mathparagraph\or \|\or **\or \dagger\dagger
   \or \ddagger\ddagger \else\@ctrerr\fi}}
\makeatother

\usepackage[pagenumbers]{cvpr} 

\usepackage{bm}

\usepackage{algorithm}
\usepackage{algorithmic}

\usepackage{tabularx}
\usepackage[table]{xcolor}
\usepackage{multirow}

\definecolor{cvprblue}{rgb}{0.21,0.49,0.74}
\usepackage[pagebackref,breaklinks,colorlinks,allcolors=cvprblue]{hyperref}

\def\confName{CVPR}
\def\confYear{2027}

\title{Text-to-Image Diffusion Distillation with \\ Conditional Attraction and Marginal Repulsion}

\author{
Lu Wang$^{1}$\quad Zhenyu Zhou$^{1}$\quad Can Wang$^{1}$\quad Chun Chen$^{1}$\quad Zeyu Zheng$^{2}$\quad Defang Chen$^{2}$\thanks{Corresponding author.}
\\
$^{1}$Zhejiang University
\quad
$^{2}$UC Berkeley\\
{\tt\small \{lu.wang,zhyzhou,wcan,chenc\}@zju.edu.cn\quad   \{zyzheng,defchern\}@berkeley.edu}
}

\usepackage{mathtools}

\begin{document}
\maketitle
\begin{abstract}
Few-step text-to-image generation can be achieved by distilling a pretrained diffusion model with Distribution Matching Distillation (DMD), or by training a generator directly on data with drifting models. These methods impose distinct training requirements: DMD incurs substantial overhead from training an auxiliary diffusion model, whereas drifting models require large sets of generated samples for each condition to estimate the drifting field. Both limitations arise from estimating the evolving conditional generator distribution. To address this issue, we propose Conditional Attraction and Marginal Repulsion (CAMR), a framework that preserves conditional attraction while defining repulsion against the marginal reference. CAMR combines a teacher-derived field formed from the conditional--unconditional score difference with a sample-derived field that repels from the evolving generator marginal, approximated using a queue shared across conditions. This formulation removes the need for auxiliary score estimation and large sample sets for each condition. Experiments on three Stable Diffusion 3 backbones demonstrate that CAMR achieves superior generation quality while reducing training time by approximately 80\% compared to DMD2.
Project page: \href{https://zju-pi.github.io/diff-distiller/camr/}{zju-pi.github.io/diff-distiller/camr}.
\end{abstract}

\section{Introduction}
\label{sec:intro}

\begin{figure}[t]
    \centering
    \begin{subfigure}[t]{\linewidth}
        \centering
        \includegraphics[width=\columnwidth]{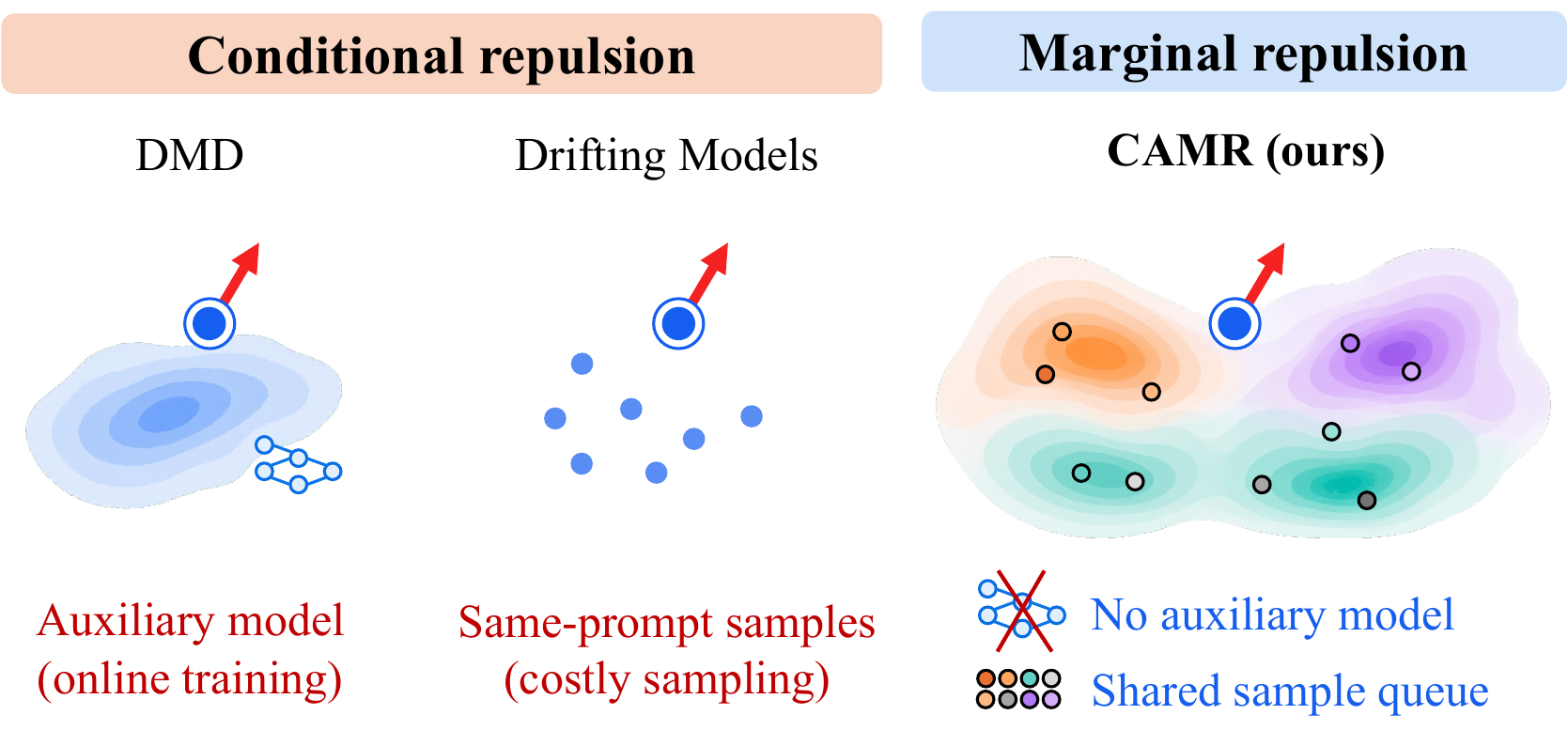}
        \caption{Overview of repulsion constructions.}
        \label{fig:position}
    \end{subfigure}
    \begin{subfigure}[t]{\linewidth}
        \centering
        \includegraphics[width=\columnwidth,trim=6bp 0 0 0,clip]{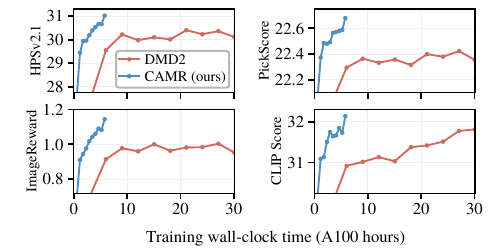}
        \caption{Performance over training time.}
        \label{fig:curve}
    \end{subfigure}
    \caption{
    (a) DMD trains an auxiliary diffusion model to estimate conditional repulsion, while drifting models require multiple generated samples under the same prompt. CAMR avoids both costs by constructing marginal repulsion.
    (b) Performance of DMD2 and CAMR with SD3.5 Medium on DrawBench~\cite{saharia2022photorealistic}. CAMR achieves strong quality with substantially less training time.}
\label{fig:teaser}
\end{figure}

Diffusion models~\cite{ho2020ddpm,song2021sde} have become a foundational paradigm for high-fidelity visual synthesis, powering large-scale text-to-image models such as SDXL~\cite{podell2024sdxl} and SD3~\cite{esser2024sd3}. However, high-quality generation typically requires dozens of iterative network evaluations, resulting in substantial cost for modern text-to-image models. Few-step diffusion distillation addresses this bottleneck by training a generator that produces high-quality samples in only a few sampling steps. Existing approaches span trajectory~\cite{salimans2022pd,meng2023distillguided,zhou2024simple}, consistency~\cite{song2023cm,kim2024ctm,luo2023lcm,heek2024multistep}, and distribution matching~\cite{luo2023diffinstruct,yin2024dmd,yin2024dmd2} perspectives. Among these, Distribution Matching Distillation (DMD)~\cite{yin2024dmd} and its improved version DMD2~\cite{yin2024dmd2} have demonstrated strong performance. Beyond distillation, drifting models~\cite{deng2026drifting} provide an alternative framework for distribution-level generative learning. 

Despite different formulations, DMD and drifting models share an attraction--repulsion structure. 
In DMD, the repulsive component relies on the evolving conditional generator score, approximated by training an auxiliary diffusion model, which increases both memory consumption and training overhead. 
Drifting models instead estimate the repulsive field from large sets of generated samples for each condition. For modern text-to-image models, assembling these sets requires repeated online generation for every prompt and incurs substantial computational cost.
We identify the need to estimate the evolving conditional generator distribution as the common source of these limitations.

Motivated by this observation, we propose Conditional Attraction and Marginal Repulsion (CAMR), a framework that preserves conditional attraction while defining repulsion against marginal references (\Cref{fig:teaser}). 
CAMR comprises two complementary fields.
The teacher-derived field is formed from the conditional--unconditional score difference, whose repulsive reference is the pretrained teacher's marginal distribution; it therefore requires no auxiliary diffusion model. 
The sample-derived field combines attraction toward paired data with repulsion from the evolving generator marginal, approximated using a queue shared across conditions. The queue reuses historical generator outputs already produced during training, avoiding the additional generation of large sample sets for each condition.
Experiments across SD3 Medium, SD3.5 Medium, and SD3.5 Large demonstrate substantial gains in training efficiency and generation quality in the 4-step setting.

Our main contributions are as follows:
\begin{itemize}
  \item We establish a unified attraction--repulsion view of DMD and drifting models, and identify the need to estimate the evolving conditional generator distribution as their shared training bottleneck.
  \item We propose CAMR, a framework that preserves conditional attraction while defining repulsion against marginal references, eliminating the need for auxiliary score estimation and large sample sets for each condition.
  \item Across three SD3 backbones, 4-step CAMR achieves superior generation quality and delivers an approximately $5\times$ training speedup over DMD2.
\end{itemize}

\section{Related Work}
\label{sec:related}

\noindent
\textbf{Teacher-based few-step distillation.}
Teacher-based few-step distillation trains a few-step generator using supervision derived from a pretrained multi-step diffusion model.
Trajectory distillation regresses generator outputs to the intermediate states along teacher ODE trajectories~\cite{luhman2021knowledge,salimans2022pd,meng2023distillguided,zhou2024simple}, whereas consistency distillation enforces self-consistency across trajectory states, encompassing both consistency and flow-map models~\cite{song2023cm,kim2024ctm,luo2023lcm,heek2024multistep,geng2025meanflow,geng2025imf}.
Distribution-matching methods instead align the perturbed teacher and generator distributions~\cite{yin2024dmd,yin2024dmd2,luo2025tdm,ge2026senseflow,liu2025decoupleddmd} but require an auxiliary diffusion model trained online.
Recent methods avoid the auxiliary model through alternative generator-side estimators: TwinFlow~\cite{cheng2026twinflow} uses self-adversarial flows, APEX~\cite{liu2026apex} derives a correction signal through condition shifting, and FSF-DMD~\cite{kim2026fsfdmd} uses the endpoint pseudo-velocity of a flow-map generator.
In contrast, CAMR achieves auxiliary-free distillation by replacing conditional generator repulsion with marginal references.

\noindent
\textbf{Sample-based distribution matching.}
A complementary line of work constructs distribution-level training objectives from empirical sample populations rather than learned score estimates.
VarFlow minimizes an energy distance between noisy marginals~\cite{shao2025varflow}, FD-Loss optimizes a Fr\'echet distance in a representation space~\cite{yang2026fdloss}, and RDM applies a maximum mean discrepancy across frozen visual representations~\cite{feng2026rdm}.
Drifting models introduce a standalone framework in which each generated sample is updated along a field constructed from positive and negative sample sets~\cite{deng2026drifting}.
TFD~\cite{zhang2026tfd} adapts this framework to text-to-image distillation by evaluating the field in the pretrained teacher's hidden representation space, but still draws multiple generated samples for every prompt.
CAMR connects these two lines of research by retaining teacher-derived semantic guidance while obtaining generator-dependent distributional correction from samples, with repulsion defined against the generator marginal through a queue shared across conditions.

\section{Preliminaries}
\label{sec:prelim}

\begin{figure*}[t]
\centering
\includegraphics[width=\textwidth,trim=25bp 11bp 33bp 11bp,clip]{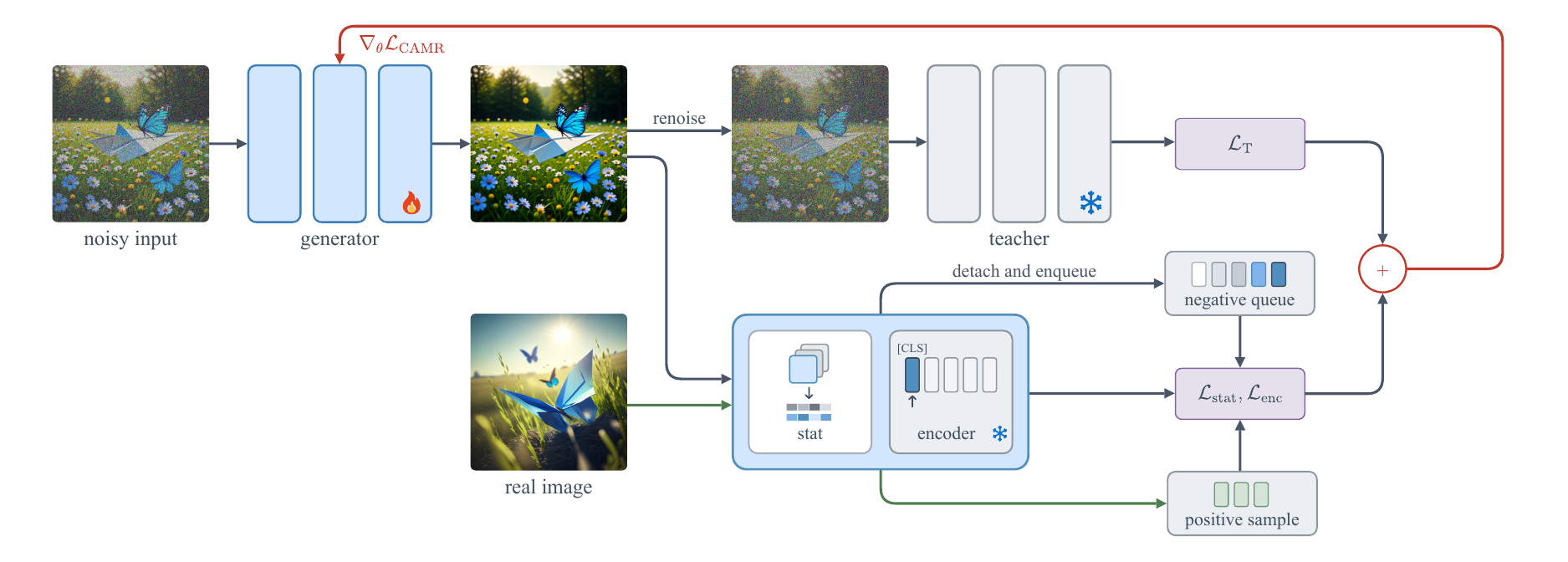}
\caption{Training pipeline of CAMR. The clean prediction from the generator is renoised to compute the loss induced by the teacher-derived field ($\mathcal{L}_{\mathrm{T}}$, top), while its channel statistics and frozen encoder features are evaluated to compute the losses induced by the sample-derived field ($\mathcal{L}_{\mathrm{stat}}$ and $\mathcal{L}_{\mathrm{enc}}$, bottom), where detached generator features populate the negative queue and positive samples are extracted offline from paired real images. All losses are summed and backpropagated ($\nabla_\theta \mathcal{L}_{\mathrm{CAMR}}$) to update the generator.}
\label{fig:pipeline}
\end{figure*}

\subsection{Text-to-Image Diffusion Models}

Let $\pi$ denote the distribution over text conditions. We draw $c\sim\pi$ and a corresponding clean sample $\bm{x}\sim p_{\mathrm{data}}(\cdot\mid c)$. For the latent diffusion models considered in this work, $\bm{x}$ denotes the latent representation of the paired image.
Diffusion models generate samples from $p_{\mathrm{data}}(\cdot\mid c)$ by reversing a forward process that gradually perturbs clean data into Gaussian noise~\cite{ho2020ddpm}. At noise level $\tau\in[0,1]$, the noised sample is given by
\begin{equation}
  \bm{x}_\tau = \alpha_\tau \bm{x} + \sigma_\tau \bm{\epsilon}, \quad \bm{\epsilon} \sim \mathcal{N}(\mathbf{0}, \mathbf{I}),
  \label{eq:renoise}
\end{equation}
where $\alpha_\tau$ and $\sigma_\tau$ are determined by the noise schedule. 
Let $p_\tau(\bm{x}_\tau\mid c)$ denote the perturbed data distribution. We use $\bm{s}_p$ to denote the score estimated by a pretrained teacher model:
\begin{equation}
  \bm{s}_p(\bm{x}_\tau,\tau,c)
  \approx
  \nabla_{\bm{x}_\tau}
  \log p_\tau(\bm{x}_\tau\mid c).
  \label{eq:teacher-score}
\end{equation}
For flow models~\cite{liu2023rectifiedflow,lipman2023flowmatching,esser2024sd3}, we denote $\bm{s}_p$ as the equivalent score obtained from the predicted velocity.

In text-to-image generation, classifier-free guidance (CFG)~\cite{ho2022cfg} combines the conditional score with the unconditional score under the empty prompt $\varnothing$. For compactness, we write $\bm{s}_p^c \coloneqq \bm{s}_p(\bm{x}_\tau,\tau,c)$ and $\bm{s}_p^\varnothing \coloneqq \bm{s}_p(\bm{x}_\tau,\tau,\varnothing)$.
Let $p_\tau(\bm{x}_\tau) \coloneqq \mathbb{E}_{c\sim\pi} \left[ p_\tau(\bm{x}_\tau\mid c) \right]$ denote the data distribution marginalized over the training prompt distribution. Under standard classifier-free training, the empty-prompt score $\bm{s}_p^\varnothing$ serves as a practical approximation to $\nabla_{\bm{x}_\tau}\log p_\tau(\bm{x}_\tau)$.
The CFG score is then given by
\begin{equation}
  \bm{s}_p^{\mathrm{cfg}} = \omega\,\bm{s}_p^c - (\omega-1)\,\bm{s}_p^\varnothing,
  \label{eq:cfg}
\end{equation}
where $\omega\geq1$ is the guidance scale. Setting $\omega=1$ recovers the conditional score, while increasing $\omega$ amplifies the conditional--unconditional score difference, improving prompt alignment at the risk of oversaturation.

\subsection{Distribution Matching Distillation}

DMD~\cite{yin2024dmd,yin2024dmd2} trains a few-step generator $G_\theta$ by matching the perturbed generator and teacher distributions over noise levels sampled during training.
Given a condition $c$ and $\bm{z}\sim\mathcal{N}(\mathbf{0},\mathbf{I})$, the generator produces $\bm{x}=G_\theta(\bm{z},c)\sim q_\theta(\cdot\mid c)$, where $q_\theta(\cdot\mid c)$ denotes the conditional generator distribution.
Perturbing $\bm{x}$ according to \cref{eq:renoise} induces the perturbed generator distribution $q_{\theta,\tau}(\cdot\mid c)$. 
We denote its conditional score estimate by $\bm{s}_q^c \coloneqq \bm{s}_q(\bm{x}_\tau,\tau,c) \approx \nabla_{\bm{x}_\tau} \log q_{\theta,\tau}(\bm{x}_\tau\mid c)$.
As this score is not directly available from $G_\theta$, DMD trains an auxiliary diffusion model online to approximate $\bm{s}_q^c$ using samples from the current generator.

Using the CFG teacher score from \cref{eq:cfg}, the DMD generator gradient can be decomposed as~\cite{liu2025decoupleddmd}
\begin{equation}
  \begin{aligned}
  \nabla_\theta\mathcal{L}_{\mathrm{DMD}}
  &= \mathbb{E}_{c,\bm{z},\tau,\bm{\epsilon}} \Bigl[ - \bigl( \bm{s}_p^{\mathrm{cfg}}-\bm{s}_q^c \bigr) \frac{\partial\bm{x}}{\partial\theta} \Bigr] \\
  &= \mathbb{E}_{c,\bm{z},\tau,\bm{\epsilon}} \Bigl[ - \Bigl( \underbrace{\bm{s}_p^c-\bm{s}_q^c}_{\text{Distribution matching}} \\
  &\phantom{=\mathbb{E}_{c,\bm{z},\tau,\bm{\epsilon}}\Bigl[} +(\omega-1) \underbrace{\bigl(\bm{s}_p^c-\bm{s}_p^\varnothing\bigr)}_{\text{CFG augmentation}} \Bigr) \frac{\partial\bm{x}}{\partial\theta} \Bigr].
  \end{aligned}
  \label{eq:dmd}
\end{equation}
For notational clarity, we omit the noise-dependent weighting introduced in DMD.
The distribution matching component serves as a distributional regularizer by comparing the conditional scores of $p_\tau(\cdot\mid c)$ and $q_{\theta,\tau}(\cdot\mid c)$. 
The CFG augmentation component provides strong conditional guidance using only the fixed teacher. However, optimizing it alone can lead to distributional collapse~\cite{liu2025decoupleddmd}.

\subsection{Drifting Models}

Drifting models~\cite{deng2026drifting} train a generator by constructing the training signal directly from data and generated samples. Let $\bm{x}=G_\theta(\bm{z},c)\sim q_\theta(\cdot\mid c)$ be a generated sample. 
With positive samples $\bm{y}^+\sim p_{\mathrm{data}}(\cdot\mid c)$ and negative samples $\bm{y}^-\sim q_\theta(\cdot\mid c)$, the drifting field is defined as
\begin{equation}
  \begin{split}
  \bm{V}_{\mathrm{drift}}(\bm{x},c)
  &= \frac{1}{Z_{+}} \mathbb{E}_{\bm{y}^+} \left[ k(\bm{x},\bm{y}^+)(\bm{y}^+-\bm{x}) \right] \\
  &\quad- \frac{1}{Z_{-}} \mathbb{E}_{\bm{y}^-} \left[ k(\bm{x},\bm{y}^-)(\bm{y}^--\bm{x}) \right],
  \end{split}
  \label{eq:drift-field}
\end{equation}
where $k$ is a nonnegative similarity kernel that assigns larger weights to nearby samples, and $Z_{+}=\mathbb{E}_{\bm{y}^+}[k(\bm{x},\bm{y}^+)]$ and $Z_{-}=\mathbb{E}_{\bm{y}^-}[k(\bm{x},\bm{y}^-)]$ are normalization factors. 
The normalized kernel weights yield an attractive displacement toward positive data samples and a repulsive displacement away from generated negative samples.

The generator is trained through the following stop-gradient regression objective:
\begin{equation}
  \mathcal{L}_{\mathrm{drift}}(\theta) = \mathbb{E}_{c,\bm{z}} \left[ \left\| \bm{x} - \mathrm{sg} \left[ \bm{x}+\bm{V}_{\mathrm{drift}}(\bm{x},c) \right] \right\|_2^2 \right],
  \label{eq:drift-loss}
\end{equation}
where $\mathrm{sg}(\cdot)$ denotes the stop-gradient operator.
At each optimization step, the displaced sample is treated as a fixed regression target, which moves the generator output along the current drifting
field. The drifting field and the corresponding objective can also be defined over feature representations rather than directly in the sample space.

\begin{table*}[t]
  \centering
  \caption{Attractive and repulsive references and their estimators. The teacher-derived field is shared by DMD and CAMR, while CAMR introduces a sample-derived field whose generator-marginal reference is estimated using a queue shared across conditions. $\dagger$ marks the estimator responsible for the practical training bottleneck. State: where the field is evaluated, the perturbed $\bm{x}_\tau$ or the clean output $\bm{x}$.}
  \label{tab:attraction-repulsion}
  \small
  \setlength{\tabcolsep}{5pt}
  \begin{tabular}{llcclcl}
    \toprule
    \multirow{2}{*}{Framework}
    & \multirow{2}{*}{Field}
    & \multirow{2}{*}{State}
    & \multicolumn{2}{c}{Attraction}
    & \multicolumn{2}{c}{Repulsion} \\
    \cmidrule(lr){4-5}
    \cmidrule(lr){6-7}
    &
    &
    & Reference
    & Estimator
    & Reference
    & Estimator \\
    \midrule
    DMD
    & Distribution matching
    & $\bm{x}_\tau$
    & $p_\tau(\cdot\mid c)$
    & Teacher score
    & $q_{\theta,\tau}(\cdot\mid c)$
    & Auxiliary diffusion model$\dagger$ \\
    DMD / CAMR
    & Teacher-derived
    & $\bm{x}_\tau$
    & $p_\tau(\cdot\mid c)$
    & Teacher score
    & $p_\tau(\cdot)$
    & Teacher score \\
    Drifting models
    & Drifting
    & $\bm{x}$
    & $p_{\mathrm{data}}(\cdot\mid c)$
    & Multiple data samples
    & $q_\theta(\cdot\mid c)$
    & Multiple generated samples$\dagger$ \\
    CAMR
    & Sample-derived
    & $\bm{x}$
    & $p_{\mathrm{data}}(\cdot\mid c)$
    & Paired sample
    & $q_\theta(\cdot)$
    & Shared queue \\
    \bottomrule
  \end{tabular}
\end{table*}

\section{Method}
\label{sec:method}

\subsection{Conditional Attraction, Marginal Repulsion}
\label{sec:motivation}

We consider DMD and drifting models through a unified attraction--repulsion view. Let $\bm{x}=G_\theta(\bm{z},c)$ be a generated sample and let $\bm{V}$ denote an update field of the same dimension as $\bm{x}$. Differentiating the stop-gradient regression
\begin{equation}
  \mathcal{L}_{\bm{V}}(\theta) = \frac{1}{2} \mathbb{E} \left[ \left\lVert \bm{x} - \mathrm{sg} \left[ \bm{x}+\bm{V} \right] \right\rVert_2^2 \right]
  \label{eq:field-regression}
\end{equation}
with respect to $\theta$ gives $\nabla_\theta\mathcal{L}_{\bm{V}} = -\mathbb{E} \left[ \bm{V} \frac{\partial\bm{x}}{\partial\theta} \right]$. 
DMD evaluates $\bm{V}$ as a score-difference field at the perturbed state $\bm{x}_\tau$, whereas drifting models construct it from kernel-weighted sample displacements at the clean output $\bm{x}$.
Both methods therefore share the same update form but differ in the reference distributions and estimators used to construct the attractive and repulsive components of $\bm{V}$.

For DMD, the distribution matching field is
\begin{equation}
    \begin{aligned}
        \bm{V}_{\mathrm{DM}}(\bm{x}_\tau,c)
        &= \bm{s}_p^c-\bm{s}_q^c \\
        &\approx \nabla_{\bm{x}_\tau} \log \frac{p_\tau(\bm{x}_\tau\mid c)}{q_{\theta,\tau}(\bm{x}_\tau\mid c)}.
        \label{eq:dmd-field}
    \end{aligned}
\end{equation}
Here, $p_\tau(\cdot\mid c)$ provides the attractive reference, whereas $q_{\theta,\tau}(\cdot\mid c)$ provides the repulsive reference. 
The generator $G_\theta$ provides samples from $q_{\theta,\tau}(\cdot\mid c)$ but not direct evaluations of its score.
DMD therefore trains an auxiliary diffusion model online to track the evolving generator distribution, introducing substantial training overhead.
Drifting models instead construct the attractive and repulsive components of \cref{eq:drift-field} using samples from $p_{\mathrm{data}}(\cdot\mid c)$ and $q_\theta(\cdot\mid c)$, respectively.
However, reliable estimation of the repulsive component requires large generated sample sets under the same condition, making this construction costly for large text-to-image generators.

The two constructions reveal a shared bottleneck: they both define repulsion against the evolving conditional generator distribution $q_\theta(\cdot\mid c)$ and therefore require this distribution to be estimated during training. 
At the same time, they provide complementary sources of supervision. 
The conditional--unconditional score difference of the pretrained teacher supplies strong semantic guidance, whereas drifting models directly correct clean generator outputs using samples.
Neither source of supervision inherently requires repulsion against the conditional generator distribution.
This observation motivates defining repulsion against marginal references shared across conditions, thereby avoiding both auxiliary diffusion model training and large sets of generated samples under the same condition.
We therefore propose \emph{Conditional Attraction and Marginal Repulsion} (CAMR), which combines teacher-derived semantic guidance with sample-derived distributional correction based on the evolving generator marginal.
\Cref{tab:attraction-repulsion} summarizes the attractive and repulsive references used by DMD, drifting models, and the two fields of CAMR, with their estimators.

The teacher-derived field retains the semantic guidance encoded by the teacher's conditional--unconditional score difference:
\begin{equation}
    \begin{aligned}
        \bm{V}_{\mathrm{T}}(\bm{x}_\tau,c)
        &= (\omega-1) \left( \bm{s}_p^c-\bm{s}_p^\varnothing \right) \\
        &\approx (\omega-1) \nabla_{\bm{x}_\tau} \log \frac{p_\tau(\bm{x}_\tau\mid c)} {p_\tau(\bm{x}_\tau)}.
    \end{aligned}
    \label{eq:teacher-field}
\end{equation}
With $\bm{s}_p^\varnothing$ serving as a practical approximation to the prompt-marginal score, $\bm{V}_{\mathrm{T}}$ attracts generated samples toward $p_\tau(\cdot\mid c)$ while repelling them from $p_\tau(\cdot)$. 
It thus recasts the CFG augmentation component in \cref{eq:dmd} as conditional attraction and marginal repulsion, requiring only the fixed pretrained teacher. 
However, since neither reference depends on the generator, the teacher-derived field cannot directly correct the generator's distributional deviations and can lead to distributional collapse when optimized in isolation~\cite{liu2025decoupleddmd}. 
CAMR complements this guidance with a sample-derived field that combines conditional data attraction with repulsion from the evolving generator marginal. We develop this sample-based construction under sparse text conditions in the following section.

\subsection{Marginal Repulsion from Shared Samples}
\label{sec:sparse}

A sample-based estimate of the drifting field requires positive samples from $p_{\mathrm{data}}(\cdot\mid c)$ and negative samples from $q_\theta(\cdot\mid c)$ under the same condition.
Reliable empirical estimation generally relies on multiple samples from both distributions.
However, in text-to-image datasets, each prompt is typically paired with only one image, while generating multiple samples for every prompt incurs substantial sampling cost. 
Since the teacher-derived field already provides condition-specific semantic guidance, CAMR uses the sample-derived field to supply complementary generator-dependent correction.
Specifically, CAMR retains conditional attraction toward the paired data sample but defines repulsion against the generator marginal $q_\theta(\cdot)=\mathbb{E}_{c\sim\pi}[q_\theta(\cdot\mid c)]$, allowing negative references to be shared across conditions.

Following drifting models, we construct the sample-derived field in a generic feature space. Let $\phi$ denote a fixed feature map and $\bm{f}=\phi(\bm{x})$ the feature representation of a clean sample. 
Since training conditions are sampled from $\pi$, a first-in-first-out (FIFO) queue $\mathcal{B}=\{\bm{f}_b^{-}\}_{b=1}^{|\mathcal{B}|}$ of detached features from recent generator outputs aggregates samples across conditions and provides an empirical approximation to the evolving generator marginal in feature space.
For the current output $\bm{x}=G_\theta(\bm{z},c)$ and its paired data sample $\bm{x}_c^{+}$, we define the sample-derived field under $\phi$ as
\begin{equation}
    \bm{V}_{\mathrm{S}}^{\phi}(\bm{x},c) = \bm{V}_{\mathrm{pair}}^{+} \left( \phi(\bm{x}); \phi(\bm{x}_c^{+}) \right) - \bm{V}_{\mathrm{queue}}^{-} \left( \phi(\bm{x}); \mathcal{B} \right).
    \label{eq:sample-derived-field}
\end{equation}
The paired sample provides conditional attraction, while the shared queue estimates repulsion from the generator marginal. The queue reuses outputs already produced during training and therefore requires no additional generator sampling.

Specifically, the paired-data attraction pulls the current feature toward the feature of its paired data reference:
\begin{equation}
    \bm{V}_{\mathrm{pair}}^{+} \left( \phi(\bm{x}); \phi(\bm{x}_c^{+}) \right) = \phi(\bm{x}_c^{+}) - \phi(\bm{x}).
    \label{eq:paired-attraction}
\end{equation}
The queue-based displacement uses the shared queue $\mathcal{B}$:
\begin{equation}
  \bm{V}_{\mathrm{queue}}^{-}\bigl(\phi(\bm{x}); \mathcal{B}\bigr) = \frac{\sum_{b=1}^{|\mathcal{B}|} k\bigl(\phi(\bm{x}), \bm{f}_b^-\bigr) \bigl(\bm{f}_b^- - \phi(\bm{x})\bigr)}{\sum_{b=1}^{|\mathcal{B}|} k\bigl(\phi(\bm{x}), \bm{f}_b^-\bigr)}.
  \label{eq:queue-repulsion}
\end{equation}
Subtracting it in \cref{eq:sample-derived-field} moves the current feature away from nearby historical generator outputs. As the queue is continually refreshed during training, the resulting repulsion adapts to the evolving generator marginal.
This construction applies to any fixed feature map $\phi$. We next instantiate it in complementary feature spaces and define the corresponding training objective.

\subsection{Multi-Representation Training}
\label{sec:objective}

\begin{algorithm}[t]
\caption{One training step of CAMR.}
\label{alg:train}
\begin{algorithmic}[1]
\REQUIRE Generator $G_\theta$, pretrained teacher $\bm{s}_p$, fixed representations $\{\phi_v\}$, FIFO queues $\{\mathcal{B}_v\}$, and paired training samples $\{(\bm{x}_c^+,c)\}$.
\STATE Sample a training pair $(\bm{x}_c^+,c)$ and $\bm{z}\sim\mathcal{N}(\mathbf{0},\mathbf{I})$, and generate $\bm{x}=G_\theta(\bm{z},c)$.
\STATE Sample $\tau$ and $\bm{\epsilon}$, and construct
$\bm{x}_\tau=\alpha_\tau\bm{x}+\sigma_\tau\bm{\epsilon}$.
\STATE Construct $\bm{V}_{\mathrm{T}}(\bm{x}_\tau,c)$ via \cref{eq:teacher-field}.
\STATE Compute $\mathcal{L}_{\mathrm{T}}$ via \cref{eq:teacher-loss}.
\FOR{$v\in\{\mathrm{stat},\mathrm{enc}\}$}
    \STATE Extract $\phi_v(\bm{x})$ and $\phi_v(\bm{x}_c^+)$.
    \STATE Construct $\bm{V}_{\mathrm{S}}^{\phi_v}(\bm{x},c)$ using $\mathcal{B}_v$ via \cref{eq:sample-derived-field}.
    \STATE Compute $\mathcal{L}_v$ via \cref{eq:sample-loss}.
\ENDFOR
\STATE Update $\theta$ using $\nabla_\theta\mathcal{L}_{\mathrm{CAMR}}$ from \cref{eq:camr-objective}.
\FOR{$v\in\{\mathrm{stat},\mathrm{enc}\}$}
    \STATE Enqueue $\mathrm{sg}[\phi_v(\bm{x})]$ into $\mathcal{B}_v$.
\ENDFOR
\end{algorithmic}
\end{algorithm}

\begin{table*}[t]
\centering
\fontsize{8pt}{9pt}\selectfont
\caption{Quantitative comparison of 4-step generation on MS-COCO and HPSv2.1 across three backbones. Gray rows denote multi-step base teachers excluded from ranking. $^{\dagger}$ indicates baselines reproduced under our unified protocol, and ${\times}2$ indicates classifier-free guidance requiring two NFEs per step. Training hours denote total A100-80GB GPU-hours ($^{\ast}$ indicates gradient checkpointing enabled to fit within single-GPU memory). Best results are in bold and second best underlined; all quality metrics are higher-is-better.}
\label{tab:main}
\begin{tabular}{llcccccccccc}
\toprule
\multirow{2}{*}{\textbf{Method}} & \multirow{2}{*}{\textbf{NFE}} & \multicolumn{4}{c}{\textbf{MS-COCO}} & \multicolumn{5}{c}{\textbf{HPSv2.1}} & \multirow{2}{*}{\shortstack{\textbf{Training}\\\textbf{hours}}} \\
\cmidrule(lr){3-6} \cmidrule(lr){7-11}
 & & PS & IR & CS & CFM & Anime & Concept & Paintings & Photo & Avg. & \\
\midrule
\addlinespace[2pt]
\multicolumn{12}{c}{\textbf{Stable Diffusion 3 Medium} $(1024 \times 1024)$} \\
\addlinespace[-1pt]
\midrule
\rowcolor{gray!15} SD3 Medium & $28\times2$ & 22.54 & 1.019 & 32.18 & 12.82 & 30.67 & 30.05 & 30.31 & 27.76 & 29.70 & -- \\
PCM & 4 & 22.24 & 0.634 & 30.52 & \underline{13.16} & 29.89 & 28.36 & 28.90 & 26.24 & 28.35 & -- \\
DMD2$^{\dagger}$ & 4 & 22.31 & 0.930 & 30.54 & 12.39 & 31.46 & 30.52 & 30.98 & 29.35 & 30.58 & 20.5 \\
Decoupled DMD$^{\dagger}$ & 4 & \textbf{22.44} & 0.913 & \underline{30.85} & 12.89 & 31.20 & 28.93 & 29.82 & 27.29 & 29.31 & 21.0 \\
FSF-DMD$^{\dagger}$ & 4 & 21.93 & 0.626 & 30.61 & \textbf{13.17} & 29.81 & 28.41 & 29.33 & 25.76 & 28.33 & 13.6$^{\ast}$ \\
T-Field only & 4 & 21.77 & 0.908 & 29.76 & -2.76 & 31.52 & 29.89 & 30.28 & 29.50 & 30.30 & 3.6 \\
T-Field + KL & 4 & 22.09 & \underline{0.978} & 30.10 & 10.24 & 32.48 & 31.16 & 31.35 & \underline{30.68} & \underline{31.42} & 3.6 \\
S-Field only & 4 & \underline{22.42} & 0.860 & \textbf{31.05} & 13.05 & \underline{32.57} & \underline{31.72} & \underline{32.36} & 28.73 & 31.35 & 3.3 \\
\textbf{CAMR} & 4 & \underline{22.42} & \textbf{1.021} & 30.74 & 12.74 & \textbf{33.36} & \textbf{32.51} & \textbf{32.67} & \textbf{30.72} & \textbf{32.32} & 4.1 \\
\midrule
\addlinespace[2pt]
\multicolumn{12}{c}{\textbf{Stable Diffusion 3.5 Medium} $(1024 \times 1024)$} \\
\addlinespace[-1pt]
\midrule
\rowcolor{gray!15} SD3.5 Medium & $28\times2$ & 22.46 & 1.041 & 32.74 & 13.05 & 31.51 & 30.56 & 30.60 & 27.73 & 30.10 & -- \\
Turbo & $4\times2$ & 21.91 & 0.580 & 31.24 & 13.00 & 29.31 & 27.16 & 28.04 & 26.10 & 27.65 & -- \\
DMD2$^{\dagger}$ & 4 & 22.50 & 1.059 & 31.43 & 12.75 & 33.41 & 32.86 & 33.17 & 30.05 & 32.37 & 30.1 \\
Decoupled DMD$^{\dagger}$ & 4 & \underline{22.57} & 1.037 & 31.59 & \underline{13.09} & 33.60 & 32.61 & 32.89 & 29.26 & 32.09 & 30.9 \\
FSF-DMD$^{\dagger}$ & 4 & 21.99 & 0.678 & 31.36 & \textbf{13.23} & 30.77 & 28.57 & 28.39 & 25.31 & 28.26 & 19.4$^{\ast}$ \\
T-Field only & 4 & 22.08 & 1.060 & 30.50 & 2.20 & 33.47 & 32.42 & 32.55 & \underline{30.75} & 32.30 & 5.3 \\
T-Field + KL & 4 & 22.47 & \textbf{1.117} & 30.89 & 12.58 & \textbf{34.44} & \underline{33.29} & \underline{33.23} & \textbf{31.04} & \underline{33.00} & 5.2 \\
S-Field only & 4 & 22.47 & 0.935 & \underline{31.60} & 13.07 & 33.11 & 32.16 & 32.72 & 28.96 & 31.74 & 4.6 \\
\textbf{CAMR} & 4 & \textbf{22.77} & \underline{1.115} & \textbf{31.63} & 12.84 & \underline{34.43} & \textbf{33.44} & \textbf{33.64} & 30.73 & \textbf{33.06} & 5.8 \\
\midrule
\addlinespace[2pt]
\multicolumn{12}{c}{\textbf{Stable Diffusion 3.5 Large} $(1024 \times 1024)$} \\
\addlinespace[-1pt]
\midrule
\rowcolor{gray!15} SD3.5 Large & $28\times2$ & 22.59 & 1.043 & 32.52 & 12.99 & 31.67 & 30.20 & 30.05 & 28.99 & 30.23 & -- \\
DMD2$^{\dagger}$ & 4 & 22.37 & 0.945 & 31.53 & 12.11 & 30.77 & 29.50 & 29.06 & 27.96 & 29.32 & 92.6 \\
T-Field only & 4 & 21.99 & 1.029 & 30.55 & -5.39 & 32.21 & 30.33 & 30.28 & 29.74 & 30.64 & 16.7 \\
T-Field + KL & 4 & 22.48 & \underline{1.110} & 31.37 & 11.65 & 33.64 & 31.58 & 31.60 & \underline{30.42} & 31.81 & 16.7 \\
S-Field only & 4 & \underline{22.87} & 1.071 & \underline{32.08} & \textbf{13.10} & \underline{33.90} & \textbf{32.87} & \textbf{33.14} & 29.59 & \underline{32.37} & 13.7 \\
\textbf{CAMR} & 4 & \textbf{22.97} & \textbf{1.172} & \textbf{32.11} & \underline{12.97} & \textbf{34.48} & \underline{32.70} & \underline{32.87} & \textbf{30.93} & \textbf{32.74} & 17.5 \\
\bottomrule
\end{tabular}
\end{table*}

We instantiate the sample-derived field in two complementary representation spaces that capture different aspects of the clean-output distribution.
First, we define a statistical representation $\phi_{\mathrm{stat}}(\bm{x}) = \bigl[\mu(\bm{x}),\,\sigma(\bm{x})\bigr]$, where $\mu(\bm{x})$ and $\sigma(\bm{x})$ denote the channel-wise mean and standard deviation of $\bm{x}$.
Although computationally lightweight, this representation primarily characterizes low-level appearance statistics and provides limited supervision for semantic content.
We therefore use an additional representation $\phi_{\mathrm{enc}}(\bm{x})$ extracted by a frozen pretrained visual encoder, which captures higher-level visual content and global structure.

We apply the sample-derived construction in \cref{eq:sample-derived-field} to each representation, yielding
$\bm{V}_{\mathrm{S}}^{\phi_{\mathrm{stat}}}$ and
$\bm{V}_{\mathrm{S}}^{\phi_{\mathrm{enc}}}$.
Both fields use the paired data sample for conditional attraction and maintain representation-specific queues of historical generator features for marginal repulsion. They therefore target complementary discrepancies in low-level feature statistics and higher-level visual content, respectively.

\noindent
\textbf{Unified training objective.}
The CAMR fields share the same structure of conditional attraction and marginal repulsion but differ in their references and representation spaces. 
The teacher-derived field contrasts the teacher conditional distribution $p_\tau(\cdot\mid c)$ with its prompt marginal $p_\tau(\cdot)$.
The two sample-derived fields use the paired data sample for conditional attraction and representation-specific queues shared across conditions for marginal repulsion.
Despite these differences, all the fields are converted into generator updates through the stop-gradient regression introduced in \cref{eq:field-regression}.
The teacher-derived field is applied through
\begin{equation}
\begin{aligned}
    \mathcal{L}_{\mathrm{T}}(\theta) = \frac{1}{2} \mathbb{E}_{c,\bm{z},\tau,\bm{\epsilon}} \left[ \left\| \bm{x}_\tau - \mathrm{sg}\!\left[ \bm{x}_\tau+\bm{V}_{\mathrm{T}}(\bm{x}_{\tau},c) \right] \right\|_2^2 \right].
\end{aligned}
\label{eq:teacher-loss}
\end{equation}
For each representation $v\in\{\mathrm{stat},\mathrm{enc}\}$, we denote the corresponding sample-derived field by $\bm{V}_{\mathrm{S}}^{\phi_v}$ and define
\begin{equation}
\begin{aligned}
    \mathcal{L}_v(\theta) = \frac{1}{2} \mathbb{E}_{c,\bm{x}_c^+,\bm{z}} \left[ \left\| \phi_v(\bm{x}) - \mathrm{sg}\!\left[ \phi_v(\bm{x})+\bm{V}_{\mathrm{S}}^{\phi_v}(\bm{x},c) \right] \right\|_2^2 \right].
\end{aligned}
\label{eq:sample-loss}
\end{equation}
The overall training objective is
\begin{equation}
    \mathcal{L}_{\mathrm{CAMR}} = \mathcal{L}_{\mathrm{T}} + \lambda_{\mathrm{stat}}\mathcal{L}_{\mathrm{stat}} + \lambda_{\mathrm{enc}}\mathcal{L}_{\mathrm{enc}}.
\label{eq:camr-objective}
\end{equation}
The teacher-derived field supplies condition-specific semantic guidance evaluated at perturbed diffusion states, while the two sample-derived fields provide generator-dependent correction in the statistical and encoder representation spaces.
The strength of the teacher-derived field is controlled by the guidance scale $\omega$, whereas $\lambda_{\mathrm{stat}}$ and $\lambda_{\mathrm{enc}}$ balance the two representation-level corrections. 
\Cref{fig:pipeline} illustrates the complete training pipeline, and \Cref{alg:train} summarizes a single training step.

\section{Experiments}
\label{sec:experiments}

\subsection{Experimental Setup}
\label{sec:exp-setup}

\noindent
\textbf{Models and baselines.}
We conduct experiments on three SD3 backbones: Stable Diffusion 3 Medium, Stable Diffusion 3.5 Medium, and Stable Diffusion 3.5 Large~\cite{esser2024sd3}. We compare CAMR with representative few-step distillation baselines, including distribution-matching methods such as DMD2~\cite{yin2024dmd2}, Decoupled DMD~\cite{liu2025decoupleddmd}, and the auxiliary-free FSF-DMD~\cite{kim2026fsfdmd}, as well as consistency and adversarial distillation approaches like PCM~\cite{wang2024phased} and Turbo~\cite{sauer2024adversarial}. For a controlled comparison, we reproduce DMD2, Decoupled DMD, and FSF-DMD under our unified training protocol, while evaluating the remaining baselines using their publicly available checkpoints.

\noindent
\textbf{Training.}
All reproduced methods are trained on a 50k subset of JourneyDB~\cite{sun2023journeydb} for 4-step generation with a guidance scale of $7.0$, where DMD2 and Decoupled DMD use only the text prompts, while FSF-DMD and CAMR also use paired real images. All models are trained for 4,000 generator updates using AdamW~\cite{kingma2014adam} with an effective batch size of 4. By default, we apply LoRA~\cite{hu2022lora} ($r{=}32$, $\alpha{=}32$) to the attention projections with a learning rate of $1\times10^{-5}$ on a single NVIDIA A100-80GB GPU; for full fine-tuning on SD3.5 Medium, we use FSDP across $2\times\text{A100-80GB}$ with a learning rate of $1\times10^{-6}$. Baselines with an auxiliary fake score model use the same parameter setup and learning rate for both networks, following DMD2~\cite{yin2024dmd2} with TTUR $5$, i.e., five auxiliary updates per generator update. Unless otherwise specified, for the loss induced by the sample-derived field, we use $\lambda_{\mathrm{stat}}{=}0.004$ and $\lambda_{\mathrm{enc}}{=}0.04$, a cross-prompt FIFO queue of size $2{,}048$, and the CLS token of a frozen DINOv2~\cite{oquab2023dinov2} as $\phi_{\mathrm{enc}}$, with the features of the paired real images precomputed offline, a one-off step that takes approximately 0.7 A100-80GB GPU-hours. We apply feature normalization with a separate scale $S_j$ for each of the three feature groups (mean, standard deviation, and encoder features) and follow drifting models~\cite{deng2026drifting} for the normalization procedure, kernel choice, and temperature settings. Implementation details are provided in \Cref{sec:supp-impl}.

\noindent
\textbf{Evaluation.}
Sampling cost is measured by the number of function evaluations (NFE). We evaluate all methods on 5k prompts from MS-COCO~\cite{lin2014microsoft} in terms of PickScore (PS)~\cite{kirstain2023pick}, ImageReward (IR)~\cite{xu2023imagereward}, CLIP Score (CS)~\cite{radford2021learning}, and Color Fidelity Metric (CFM)~\cite{fang2026cfm}, and on 3.2k prompts from HPSv2.1~\cite{wu2023human} in terms of HPSv2.1 scores across its four style categories: Anime, Concept-art, Paintings, and Photo. To trace quality against training cost, we additionally evaluate the checkpoints saved every 400 generator updates, from 400 to 4{,}000, on the 200 prompts of DrawBench~\cite{saharia2022photorealistic}. Unlike preference and alignment metrics, CFM assesses color fidelity and is the only reported metric sensitive to oversaturation; because a high CFM score alone does not guarantee superior perceptual quality, we interpret it alongside the preference and alignment metrics.

\begin{table}[t]
  \centering
    \caption{Full fine-tuning comparison on SD3.5 Medium using 2$\times$A100-80GB GPUs with FSDP. Mem reports peak per-GPU memory (GB), and Hours denotes total A100-80GB GPU-hours. $^{\dagger}$ indicates our reproduction. Best values in each column are in bold (lower is better for Mem and Hours, and higher for the rest).}
    \label{tab:fullft}
    \fontsize{8pt}{9.2pt}\selectfont
    \setlength{\tabcolsep}{3.2pt}
    \begin{tabular}{lccccccc}
    \toprule
    \multirow{2}{*}{\textbf{Method}}
    & \multirow{2}{*}{\textbf{Mem}}
    & \multirow{2}{*}{\textbf{Hours}}
    & \multicolumn{4}{c}{\textbf{MS-COCO}}
    & \multicolumn{1}{c}{\textbf{HPSv2.1}} \\
    \cmidrule(lr){4-7} \cmidrule(lr){8-8}
    & & & PS & IR & CS & CFM & Avg. \\
    \midrule
    DMD2$^{\dagger}$
    & 63.2
    & 77.0
    & 22.71
    & 1.126
    & 31.82
    & \textbf{12.90}
    & \textbf{32.90} \\
    \textbf{CAMR}
    & \textbf{46.7}
    & \textbf{15.1}
    & \textbf{22.74}
    & \textbf{1.197}
    & \textbf{31.98}
    & 12.85
    & 32.55 \\
    \bottomrule
  \end{tabular}
\end{table}

\begin{table}[t]
  \centering
  \caption{Ablations on SD3.5 Medium. Gray rows indicate the default setting used in the main table ($\lambda_{\mathrm{stat}}{=}0.004$, $\lambda_{\mathrm{enc}}{=}0.04$, DINOv2-CLS encoder, and queue size $2{,}048$). Unless explicitly varied, all other hyperparameters remain fixed at their default values. Best results in each block are in bold.}
  \label{tab:abl}
  \fontsize{8pt}{9.2pt}\selectfont
  \setlength{\tabcolsep}{2.8pt}
  \begin{tabular}{lccccc}
    \toprule
    \multirow{2}{*}{\textbf{Configuration}}
	& \multicolumn{4}{c}{\textbf{MS-COCO}}
	& \multicolumn{1}{c}{\textbf{HPSv2.1}} \\
    \cmidrule(lr){2-5} \cmidrule(lr){6-6}
	& PS & IR & CS & CFM & Avg. \\
    \midrule
    \multicolumn{6}{l}{\emph{Loss Components}} \\
    \quad T-Field only
	& 22.08
	& 1.060
	& 30.50
	& 2.20
	& 32.30 \\
    \quad T-Field + S-Field (stat)
	& 22.55
	& 1.081
	& 31.25
	& 12.83
	& 32.31 \\
    \quad T-Field + S-Field (enc)
	& 22.23
	& 1.058
	& 31.31
	& 3.77
	& 32.72 \\
    \quad S-Field only (stat + enc)
	& 22.47
	& 0.935
	& 31.60
	& \textbf{13.07}
	& 31.74 \\
    \rowcolor{gray!15} \quad T-Field + S-Field (stat + enc)
	& \textbf{22.77}
	& \textbf{1.115}
	& \textbf{31.63}
	& 12.84
	& \textbf{33.06} \\
    \midrule
    \multicolumn{6}{l}{\emph{$\lambda_{\mathrm{stat}}$}} \\
    \quad $0.002$
	& 22.67
	& 1.111
	& 31.59
	& 12.85
	& 33.04 \\
    \rowcolor{gray!15} \quad $0.004$
	& \textbf{22.77}
	& \textbf{1.115}
	& \textbf{31.63}
	& 12.84
	& \textbf{33.06} \\
    \quad $0.008$
	& 22.76
	& 1.098
	& 31.61
	& \textbf{12.94}
	& 32.80 \\
    \midrule
    \multicolumn{6}{l}{\emph{$\lambda_{\mathrm{enc}}$}} \\
    \quad $0.020$
	& 22.69
	& \textbf{1.117}
	& 31.44
	& 12.83
	& 32.94 \\
    \rowcolor{gray!15} \quad $0.040$
	& \textbf{22.77}
	& 1.115
	& 31.63
	& 12.84
	& \textbf{33.06} \\
    \quad $0.080$
	& 22.70
	& 1.071
	& \textbf{31.64}
	& \textbf{12.93}
	& 32.77 \\
    \midrule
    \multicolumn{6}{l}{\emph{Encoder}} \\
    \rowcolor{gray!15} \quad DINOv2-CLS~\cite{oquab2023dinov2}
	& 22.77
	& 1.115
	& 31.63
	& 12.84
	& 33.06 \\
    \quad CLIP-CLS~\cite{radford2021learning}
	& \textbf{22.82}
	& 1.105
	& \textbf{31.65}
	& \textbf{12.88}
	& \textbf{33.24} \\
    \quad SigLIP-ATTN~\cite{zhai2023siglip}
	& 22.80
	& \textbf{1.125}
	& 31.55
	& 12.86
	& 33.23 \\
    \midrule
    \multicolumn{6}{l}{\emph{Queue Size}} \\
    \rowcolor{gray!15} \quad $2{,}048$
	& \textbf{22.77}
	& \textbf{1.115}
	& \textbf{31.63}
	& 12.84
	& \textbf{33.06} \\
    \quad $256$
	& 22.66
	& 1.096
	& 31.55
	& 12.88
	& 32.63 \\
    \quad $32$
	& 22.69
	& 1.094
	& 31.54
	& 12.84
	& 32.85 \\
    \quad $4$
	& 22.67
	& 1.090
	& 31.43
	& \textbf{12.90}
	& 33.00 \\
    \bottomrule
  \end{tabular}
\end{table}

\begin{figure*}[t]
    \centering
    \begin{subfigure}[t]{\linewidth}
        \centering
        \includegraphics[width=\textwidth]{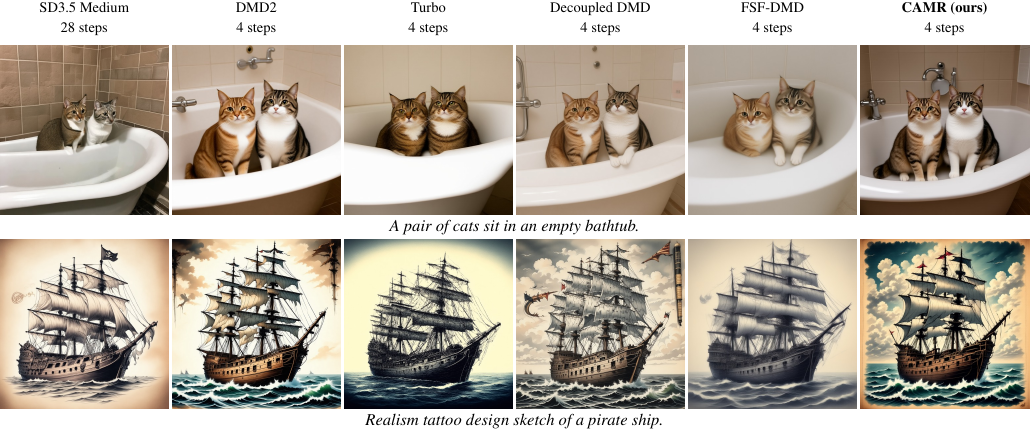}
        \par\nointerlineskip
        \captionsetup{skip=0pt}
        \caption{Comparison with baselines.}
        \label{fig:qual_main}
    \end{subfigure}
    \par\vspace{8pt}
    \begin{subfigure}[t]{\linewidth}
        \centering
        \includegraphics[width=\columnwidth]{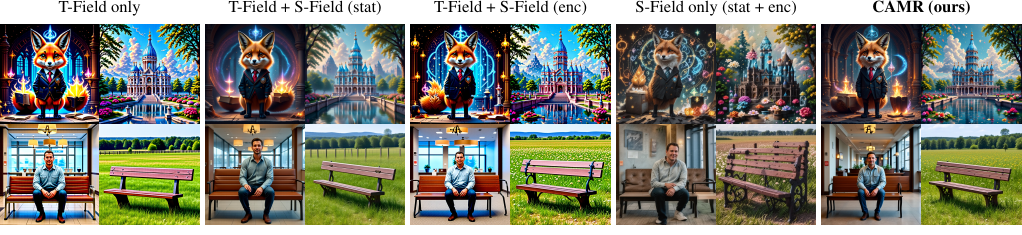}
        \caption{Ablation of loss components in \Cref{tab:abl}.}
        \label{fig:qual_abl}
    \end{subfigure}
    \caption{Qualitative results on SD3.5 Medium at 4 steps. (a) Comparison against baselines. (b) Ablation of loss components in \Cref{tab:abl}: T-Field provides strong semantic guidance but suffers from color oversaturation, S-Field (stat) anchors low-level feature statistics to mitigate this artifact, and S-Field (enc) matches high-level visual semantics to sharpen fine details.}
    \label{fig:qual}
\end{figure*}

\subsection{Main Results}
\label{sec:exp-main}

\noindent
\textbf{4-step generation.}
In \Cref{tab:main}, we evaluate 4-step generation across all three backbones alongside three controlled variants that isolate the losses of the teacher-derived field (T-Field) and the sample-derived field (S-Field): T-Field only, S-Field only, and T-Field + KL, where the KL term denotes the non-parametric per-image mean-variance regularization from Decoupled DMD~\cite{liu2025decoupleddmd}.
CAMR achieves the best overall quality across all backbones, ranking first on average HPSv2.1, top-two on PickScore and ImageReward, and first on CLIP Score for both SD3.5 backbones while maintaining teacher-level CFM.
These results also confirm the complementary effect of combining T-Field and S-Field, and qualitative comparisons in \Cref{fig:qual_main} further demonstrate improved generation quality.

\noindent
\textbf{Training acceleration and full fine-tuning.}
By dispensing with an auxiliary model, CAMR achieves an approximately $5\times$ wall-clock training speedup over DMD2 under an identical budget of 4,000 generator updates in the LoRA setting (\Cref{tab:main}) while delivering superior quality. As illustrated in \Cref{fig:curve}, CAMR consistently outperforms DMD2 at matching wall-clock times and surpasses its entire training curve. We further evaluate full fine-tuning against DMD2 on SD3.5 Medium (\Cref{tab:fullft}). Since full fine-tuning of DMD2 exceeds single-GPU memory limits, both methods use the 2-GPU FSDP setup for a fair comparison. Under this setup, CAMR lowers peak per-GPU memory consumption by $26.1\%$ and achieves a $5\times$ training speedup relative to DMD2, while outperforming DMD2 on ImageReward and CLIP Score and achieving comparable HPSv2.1 scores.

\subsection{Ablation Study}
\label{sec:exp-abl}

We conduct systematic ablation studies on SD3.5 Medium to examine the contribution of each component and design choice in CAMR, as summarized in \Cref{tab:abl}.

Regarding loss components, neither T-Field only, which suffers from severe oversaturation and a correspondingly low CFM, nor S-Field only, which degrades human preference metrics such as ImageReward and HPSv2.1, suffices in isolation. Dissecting S-Field further reveals distinct roles for its two views: adding S-Field (stat) alone substantially improves the CFM by anchoring low-level feature statistics, whereas adding S-Field (enc) mainly improves semantic and aesthetic alignment (CLIP Score and HPSv2.1), leaving CFM at the T-Field-only level. The two views therefore improve different metrics, color fidelity in one case and preference and alignment in the other, and neither view alone suffices (\Cref{fig:qual_abl}). Combining both views with T-Field achieves the strongest overall performance.

We further ablate loss weights, feature encoders, and queue sizes. Performance remains stable across a $2\times$ variation around the default loss weights ($\lambda_{\mathrm{stat}}{=}0.004$ and $\lambda_{\mathrm{enc}}{=}0.04$), with larger weights slightly degrading ImageReward and HPSv2.1. For the feature encoder, although CLIP-CLS~\cite{radford2021learning} achieves comparable or slightly stronger results, we adopt the self-supervised DINOv2-CLS by default to avoid direct overlap with CLIP-based evaluation metrics (CLIP Score, PickScore, and HPSv2.1). Finally, enlarging the cross-prompt FIFO queue from $4$ to $2{,}048$ consistently improves PickScore, ImageReward, and CLIP Score.

\section{Conclusion}
\label{sec:conclusion}

In this paper, we analyze DMD and drifting models through a unified attraction--repulsion lens and find that the estimation of the evolving conditional generator distribution accounts for their shared training bottleneck. To address this, we propose Conditional Attraction and Marginal Repulsion (CAMR), which preserves conditional attraction while replacing conditional repulsion with marginal repulsion. Without an auxiliary diffusion model or multiple samples per prompt, 4-step CAMR 
delivers an approximately $5\times$ training speedup over DMD2 and achieves superior generation quality on multiple Stable Diffusion 3 models. Two directions remain for exploration. First, replacing conditional with marginal repulsion warrants deeper theoretical analysis. Second, CAMR still relies on paired prompt--image data, leaving a real-data-free formulation unexplored.

\section*{LLM Usage Statement}

Large language models and coding agents were used in the preparation of this work. Specifically, Pi Coding Agent with DeepSeek V4.1 Flash was used to assist with code implementation and experiment execution, whereas all research ideas and experimental designs were conceived by the authors. In addition, Gemini and Claude were used for language editing and polishing of the manuscript text. All generated code, experimental results, and revised text were thoroughly reviewed by the authors, who take full responsibility for the final content and claims of this work.

{
    \small
    \bibliographystyle{ieeenat_fullname}
    \bibliography{main}
}

\ifdefined\SUPPBUILD\else
\clearpage
\maketitlesupplementary
\appendix
\fi
\crefalias{section}{appendix}
\crefalias{subsection}{appendix}

\section{Implementation Details}
\label{sec:supp-impl}

\subsection{Training Configuration}
\label{sec:supp-config}

All reproduced baselines and our method share the same training setup, isolating algorithmic differences to the method-specific configurations detailed in \Cref{sec:supp-methods}. Specifically, models are trained on a $50\text{k}$ subset of JourneyDB~\cite{sun2023journeydb} for $4{,}000$ generator updates with a global batch size of $4$ (constrained by available compute resources) and a fixed random seed using the AdamW~\cite{kingma2014adam} optimizer. For LoRA~\cite{hu2022lora} configurations, adapters with rank $r{=}32$ and $\alpha{=}32$ are applied to the attention projections (\texttt{to\_q}, \texttt{to\_k}, \texttt{to\_v}, and \texttt{to\_out.0}) across all MMDiT blocks and trained on a single NVIDIA A100-80GB GPU at a constant learning rate of $1\times10^{-5}$. For full fine-tuning, the model is trained via FSDP across $2\times\text{A100-80GB}$ GPUs at a constant learning rate of $1\times10^{-6}$ with transformer gradient checkpointing.

\subsection{Sample-Derived Field}
\label{sec:supp-sample-field}

Following the main paper, the sample-derived objective is evaluated across two representations $v \in \{\mathrm{stat}, \mathrm{enc}\}$. In our implementation, each representation $v$ is partitioned into $M_v$ disjoint feature cells indexed by $j \in \{1, \dots, M_v\}$ (with $M_{\mathrm{stat}}{=}2$ and $M_{\mathrm{enc}}{=}1$), and its loss is summed over its cells as $\mathcal{L}_v = \sum_{j=1}^{M_v} \mathcal{L}_{v,j}$. For cell $(v, j)$, let $\phi_{v,j}$ denote the raw feature map and $\hat{\phi}_{v,j}(\bm{x}) = \phi_{v,j}(\bm{x}) / S_{v,j}$ denote its scale-normalized counterpart, with each cell maintaining its own scale $S_{v,j}$ and cross-prompt FIFO queue $\mathcal{B}_{v,j} = \{\hat{\bm{f}}_{v,j,b}^-\}_{b=1}^{|\mathcal{B}_{v,j}|}$ of normalized historical generator features. The per-cell objective and update field take the form
\begin{equation}
\mathcal{L}_{v,j} = \tfrac{1}{2}\,\mathbb{E}\bigl\|\hat{\phi}_{v,j}(\bm{x}) - \mathrm{sg}\bigl[\hat{\phi}_{v,j}(\bm{x}) + \bm{V}_{\mathrm{S}}^{\hat{\phi}_{v,j}}(\bm{x}, c)\bigr]\bigr\|_2^2,
\label{eq:supp-loss}
\end{equation}
\begin{equation}
\bm{V}_{\mathrm{S}}^{\hat{\phi}_{v,j}}(\bm{x}, c) = \hat{\phi}_{v,j}(\bm{x}_c^+) - \sum_{b=1}^{|\mathcal{B}_{v,j}|} w_{v,j,b}\,\hat{\bm{f}}_{v,j,b}^-,
\label{eq:supp-field}
\end{equation}
\begin{equation}
w_{v,j,b} = \frac{k\bigl(\hat{\phi}_{v,j}(\bm{x}),\, \hat{\bm{f}}_{v,j,b}^-\bigr)}{\sum_{b'} k\bigl(\hat{\phi}_{v,j}(\bm{x}),\, \hat{\bm{f}}_{v,j,b'}^-\bigr)},
\label{eq:supp-weights}
\end{equation}
where $b$ indexes all entries in $\mathcal{B}_{v,j}$, and gradients backpropagate solely through the query feature $\hat{\phi}_{v,j}(\bm{x})$ while both reference features remain detached.

\paragraph*{Representations and Data.}

The three cells across $v \in \{\mathrm{stat}, \mathrm{enc}\}$ correspond directly to the three feature groups in the experimental setup of the main paper. Specifically, $v{=}\mathrm{stat}$ partitions the $16$-channel VAE latent statistics into two separate $16$-dimensional cells: the per-channel spatial mean ($j{=}1$) and the per-channel spatial standard deviation ($j{=}2$). In contrast, $v{=}\mathrm{enc}$ forms a single $1{,}024$-dimensional cell ($j{=}1$) given by the $\ell_2$-normalized \texttt{CLS} token of a frozen DINOv2-L~\cite{oquab2023dinov2} encoder.

For the $50\text{k}$ JourneyDB training subset, each reference image is resized so that the shorter side is $1{,}024$ pixels and center-cropped to $1{,}024\times1{,}024$. For $v{=}\mathrm{stat}$, positive features are computed from the $16$-channel latents obtained by encoding the preprocessed real images through the VAE encoder, while query features are computed directly from the generated latents during training. For $v{=}\mathrm{enc}$, positive features are extracted directly from the real RGB images, whereas query features are obtained by decoding the generated latents into pixel space via a frozen TAESD3~\cite{bohan2023taesd} decoder before extracting DINOv2-L \texttt{CLS} tokens; both pixel-space branches apply anti-aliased bicubic resizing to $518\times518$. TAESD3 is used exclusively along this training branch because of its low decoding cost, while full VAE decoding is used for sampling and evaluation. All positive features $\phi_{v,j}(\bm{x}_c^+)$ are precomputed offline in prompt order, taking approximately $0.7$ A100-80GB GPU-hours, which is excluded from the training GPU-hours reported in the main paper.

\paragraph*{Kernel, Temperature and Normalization.}

Following the scale normalization of drifting models~\cite{deng2026drifting}, each cell's scale factor $S_{v,j}$ is defined by
\begin{equation}
S_{v,j} = \frac{1}{\sqrt{C_{v,j}}}\,\mathbb{E}\bigl\|\phi_{v,j}(\bm{x}) - \phi_{v,j}(\bm{y})\bigr\|_2,
\label{eq:supp-sj}
\end{equation}
where $\bm{x}$ and $\bm{y}$ are independent reference samples and $C_{v,j}$ is the cell feature dimensionality ($16$ for $v{=}\mathrm{stat}$ and $1{,}024$ for $v{=}\mathrm{enc}$), normalizing the expected pairwise distance to $\sqrt{C_{v,j}}$. Rather than re-estimating $S_{v,j}$ online over each training batch as in drifting models, we compute it once offline over $100\text{k}$ random pairs of precomputed positive reference features. Within each cell $(v, j)$, similarity between scale-normalized features $\hat{\phi}_{v,j}$ is measured via the Laplace kernel $k(\bm{u}, \bm{v}) = \exp\bigl(-\|\bm{u} - \bm{v}\|_2 / h\bigr)$ with bandwidth
\begin{equation}
h = \kappa \cdot \max\Bigl(\tfrac{1}{2}\bigl(\bar{d}_{v,j}^{\,+} + \bar{d}_{v,j}^{\,-}\bigr),\, 0.05\Bigr),
\label{eq:supp-width}
\end{equation}
where $\kappa$ is the kernel temperature, $\bar{d}_{v,j}^{\,+}$ and $\bar{d}_{v,j}^{\,-}$ are the mean query-to-positive and query-to-negative $\ell_2$ distances, and $0.05$ floors the mean distance. Whereas drifting models set the bandwidth directly from the normalized feature scale $\kappa\sqrt{C_{v,j}}$, we estimate it empirically at each training step from the mean query-to-reference distance, which adapts to the current generator distribution during training. Across all cells, we evaluate $\bm{V}_{\mathrm{S}}^{\hat{\phi}_{v,j}}$ at the three temperatures $\kappa \in \{0.02, 0.05, 0.2\}$ and sum the resulting fields.

We also introduce two departures from the standard drifting implementation. First, we omit the per-cell drift normalization so that $\lambda_{\mathrm{stat}}$ and $\lambda_{\mathrm{enc}}$ directly govern the relative weighting across representations. Second, whereas drifting models normalize positive and negative kernel weights jointly, \cref{eq:supp-field,eq:supp-weights} normalize the two sides separately, because our two sides are a single paired image and a queue of $2{,}048$ generated features: coupling their normalization would let the queue, rather than the geometry, set the balance between attraction and repulsion.

\paragraph*{Queue.}
Each cell maintains a dedicated first-in-first-out queue, stored in CPU memory with gradients detached. After computing the loss at each step, the current $S_{v,j}$-normalized features are enqueued, and all cached features participate in \cref{eq:supp-field} without subsampling. Because the queue is shared across prompts, the negative distribution estimates the marginal distribution of the generator rather than any prompt-specific conditional distribution.

\subsection{Methods}
\label{sec:supp-methods}

\paragraph*{DMD2.}
DMD2~\cite{yin2024dmd2} couples three ingredients: a two-timescale update rule (TTUR), backward simulation along the student trajectory, and a GAN loss. In the main paper, we retain $\text{TTUR}{=}5$, meaning five auxiliary updates per generator update, and ODE backward simulation, while omitting the GAN loss; the effect of adding the GAN loss is evaluated separately in \Cref{sec:supp-gan}. The real score model uses classifier-free guidance (CFG)~\cite{ho2022cfg} with a scale of $7.0$. The auxiliary score model mirrors the generator's parameterization, using a second LoRA adapter of identical configuration on the shared transformer for LoRA fine-tuning or a separate copy of the backbone for full fine-tuning, and is trained at the same learning rate as the generator.

\paragraph*{Decoupled DMD.}
Decoupled DMD~\cite{liu2025decoupleddmd} splits the DMD objective into a distribution-matching (DM) term and a CFG augmentation (CA) term, re-noising the DM term across the full training timestep range while constraining the CA term to at or below the generator's current step. All other training settings follow the DMD2 setup above. In the main table, \textbf{T-Field + KL} employs the non-parametric mean-variance regularizer introduced in the same work with a weight of $1.0$ as an ablation baseline for our method.

\paragraph*{FSF-DMD.}
FSF-DMD~\cite{kim2026fsfdmd} replaces the auxiliary score prediction with the endpoint pseudo-velocity of a flow-map generator, paired with a flow-map consistency loss. We adapt its objective to a flow-map variant of the SD3 transformer and increase the distribution-matching weight $\lambda$ from $0.05$ to $1.0$, since the original value gave markedly worse results under our setup. All other settings follow the DMD2 setup above. Gradient checkpointing is enabled to satisfy GPU memory constraints, so its wall-clock training time is not directly comparable to that of the other methods.

\paragraph*{CAMR.}
CAMR optimizes the unified objective in the main paper with default weights $\lambda_{\mathrm{stat}}{=}0.004$ and $\lambda_{\mathrm{enc}}{=}0.04$ across all three backbones (unless otherwise noted), using the same guidance scale of $7.0$. It trains no auxiliary score network and generates no additional samples during training, following the sample-derived field, queue, and normalization configurations detailed in \Cref{sec:supp-sample-field}. All other training settings follow the DMD2 setup above.

\paragraph*{Note on TFD.}
We do not include a quantitative comparison with TFD~\cite{zhang2026tfd} because its feature extraction is tailored to the intermediate blocks of the SDXL U-Net and does not directly transfer to the MMDiT architecture of SD3 without architectural redesign. Moreover, TFD requires multiple positive and negative samples per prompt, entailing both multi-step teacher sampling and repeated student generation, which incurs substantially higher training cost under our compute budget.

\section{Additional Results}
\label{sec:supp-results}

\begin{figure*}[t]
  \centering
  \includegraphics[width=\textwidth]{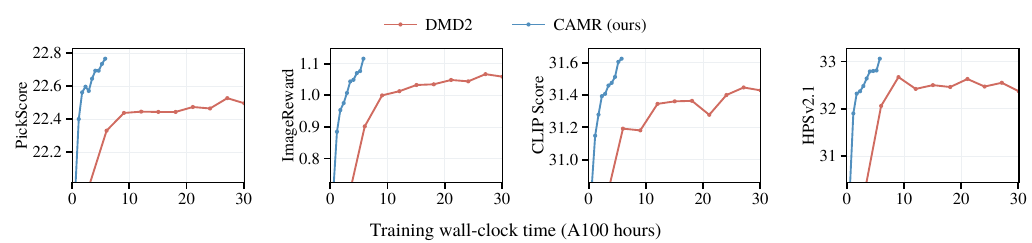}
  \caption{Quality against training wall-clock time on SD3.5 Medium, measured on MS-COCO (PickScore, ImageReward, and CLIP Score) and HPSv2.1 (average score). Each point is one checkpoint saved every $400$ generator updates.}
  \label{fig:supp-curve}
\end{figure*}

\subsection{GAN Loss}
\label{sec:supp-gan}

\begin{table}[t]
  \centering
  \caption{Effect of a GAN loss on SD3.5 Medium. Adding a GAN loss requires two A100-80GB GPUs, whereas both base methods train on a single GPU. Best results in each column are in bold and all metrics are higher-is-better.}
  \label{tab:supp-gan}
  \fontsize{8pt}{9.2pt}\selectfont
  \setlength{\tabcolsep}{3pt}
  \begin{tabular}{lccccc}
    \toprule
    \multirow{2}{*}{\textbf{Method}}
	& \multicolumn{4}{c}{\textbf{MS-COCO}}
	& \multicolumn{1}{c}{\textbf{HPSv2.1}} \\
    \cmidrule(lr){2-5} \cmidrule(lr){6-6}
	& PS & IR & CS & CFM & Avg. \\
    \midrule
    DMD2
	& 22.50
	& 1.059
	& 31.43
	& 12.75
	& 32.37 \\
    DMD2 + GAN
	& 22.55
	& 1.074
	& 31.54
	& 12.82
	& 32.55 \\
    \midrule
    CAMR
	& \textbf{22.77}
	& \textbf{1.115}
	& 31.63
	& 12.84
	& \textbf{33.06} \\
    CAMR + GAN
	& 22.70
	& 1.078
	& \textbf{31.74}
	& \textbf{12.93}
	& 32.65 \\
    \bottomrule
  \end{tabular}
\end{table}

The baselines in the main table are trained without a GAN loss. To verify that this choice does not favor our method, we retrain both DMD2 and CAMR on SD3.5 Medium with a GAN loss. Following SenseFlow~\cite{ge2026senseflow}, we employ a conditional projection discriminator built on a frozen DINOv2~\cite{oquab2023dinov2} backbone with trainable heads conditioned on CLIP~\cite{radford2021learning} text embeddings, trained with a hinge objective at a loss weight of $0.5$.

As shown in \Cref{tab:supp-gan}, adding a GAN loss affects the two methods differently: it consistently improves DMD2 across the preference and alignment metrics, whereas on CAMR it slightly raises CLIP Score while lowering the preference scores. Nevertheless, both CAMR and CAMR + GAN still outperform DMD2 + GAN across all metrics in \Cref{tab:supp-gan}, while omitting the GAN loss already yields the best overall preference quality. The absence of a GAN loss is therefore not what separates the two methods.

\subsection{Sample Diversity}
\label{sec:supp-div}

\begin{table}[t]
  \centering
  \caption{Sample diversity on SD3.5 Medium. The best value among the distilled methods is in bold, and higher is better.}
  \label{tab:supp-div}
  \fontsize{8pt}{9.2pt}\selectfont
  \setlength{\tabcolsep}{3pt}
  \begin{tabular}{lc}
    \toprule
    \textbf{Method} & \textbf{LPIPS diversity} \\
    \midrule
    Teacher (28 steps)
	& 0.709 \\
    \midrule
    DMD2
	& \textbf{0.661} \\
    T-Field only
	& 0.632 \\
    S-Field only
	& 0.637 \\
    CAMR
	& 0.622 \\
    \bottomrule
  \end{tabular}
\end{table}

Following DMD2~\cite{yin2024dmd2}, we evaluate within-prompt sample diversity using the average pairwise LPIPS~\cite{zhang2018perceptual} distance across four generated images per prompt over the 128 prompts from LADD~\cite{sauer2024ladd}.

As shown in \Cref{tab:supp-div}, removing the distribution-matching field costs some diversity: T-Field alone falls below DMD2, while the sample-derived field performs comparably to T-Field alone and does not close this gap. Combining the two fields in CAMR yields the lowest diversity among the compared methods. Sample diversity is therefore the axis on which CAMR does not match DMD2, reflecting a trade-off between intra-prompt variation and the gains in preference, alignment, and training cost reported in the main paper.

\subsection{Quality against Training Cost}

\Cref{fig:supp-curve} extends the training-time comparison in the main paper from DrawBench~\cite{saharia2022photorealistic} to the MS-COCO~\cite{lin2014microsoft} and HPSv2.1~\cite{wu2023human} evaluation sets. Consistent with the DrawBench results, CAMR outperforms DMD2 at matching wall-clock times and surpasses its entire training curve across all four metrics.

\subsection{2-Step Generation}

\begin{table}[t]
  \centering
  \caption{2-step generation on SD3.5 Medium. Hours are total A100-80GB GPU-hours on a single GPU. Best values in each column are in bold (lower is better for Hours, and higher for the rest).}
  \label{tab:supp-2step}
  \fontsize{8pt}{9.2pt}\selectfont
  \setlength{\tabcolsep}{3pt}
  \begin{tabular}{lcccccc}
    \toprule
    \multirow{2}{*}{\textbf{Method}}
	& \multicolumn{4}{c}{\textbf{MS-COCO}}
	& \multicolumn{1}{c}{\textbf{HPSv2.1}}
	& \multicolumn{1}{c}{\multirow{2}{*}{\textbf{Hours}}} \\
    \cmidrule(lr){2-5} \cmidrule(lr){6-6}
	& PS & IR & CS & CFM & Avg. & \\
    \midrule
    DMD2
	& 22.10
	& 0.970
	& 31.63
	& \textbf{13.10}
	& 30.86
	& 23.0 \\
    T-Field only
	& 21.73
	& 0.926
	& 30.64
	& 6.41
	& 30.35
	& \textbf{3.8} \\
    CAMR
	& \textbf{22.37}
	& \textbf{1.064}
	& \textbf{32.01}
	& 13.02
	& \textbf{31.86}
	& 4.3 \\
    \bottomrule
  \end{tabular}
\end{table}

We also train DMD2, T-Field only, and CAMR in the 2-step setting, keeping all other training and evaluation settings identical to the 4-step runs. As shown in \Cref{tab:supp-2step}, CAMR maintains its advantage over DMD2 across the preference and alignment metrics while preserving the same training-cost reduction, indicating that our 4-step findings carry over to 2-step generation.

\subsection{Additional Qualitative Results}
\label{sec:supp-qual}

\begin{figure*}[p]
  \centering
  \includegraphics[width=0.97\textwidth]{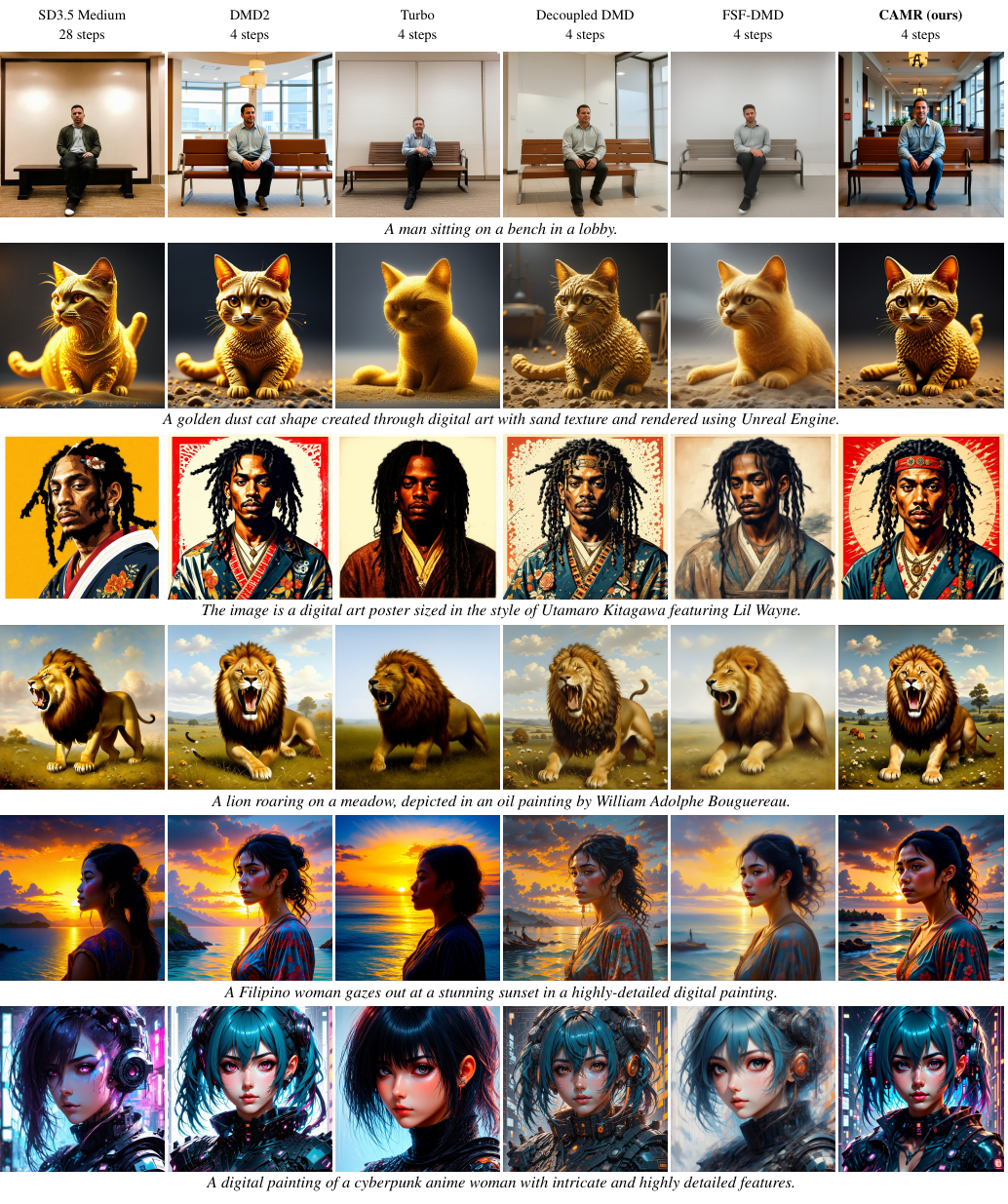}
  \caption{Qualitative comparison on SD3.5 Medium at 4 steps ($1024 \times 1024$), comparing the 28-step teacher against 4-step DMD2, Turbo, Decoupled DMD, FSF-DMD, and CAMR on additional prompts with matched random seeds.}
  \label{fig:supp-qual-baselines}
\end{figure*}

\begin{figure*}[p]
  \centering
  \includegraphics[width=0.97\textwidth]{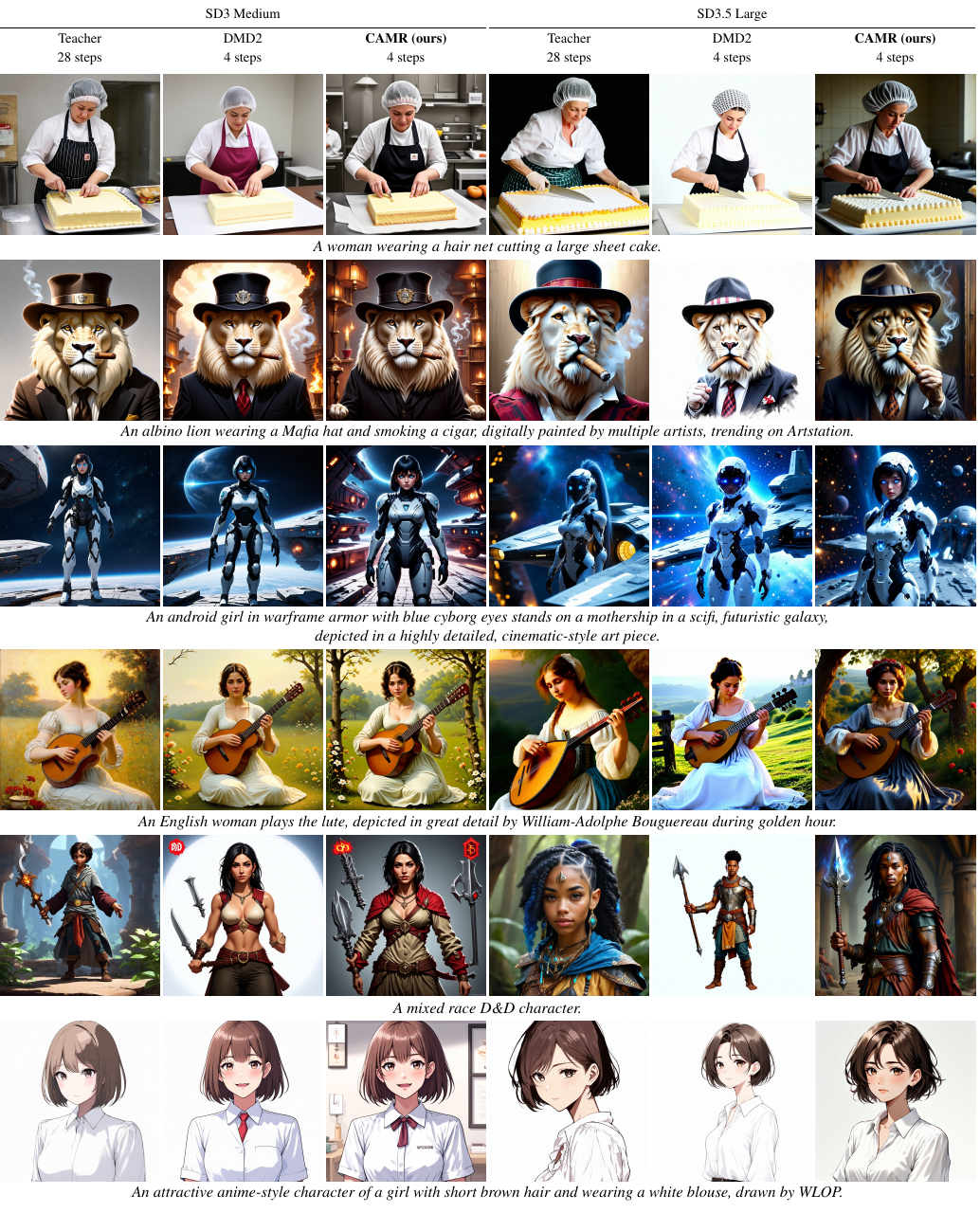}
  \caption{Qualitative comparison on SD3 Medium (left) and SD3.5 Large (right) at 4 steps ($1024 \times 1024$), comparing the 28-step teacher against 4-step DMD2 and CAMR on identical prompts with matched random seeds.}
  \label{fig:supp-qual-backbones}
\end{figure*}

\Cref{fig:supp-qual-baselines,fig:supp-qual-backbones} provide additional 4-step qualitative comparisons across prompts and backbones at $1024 \times 1024$ resolution using identical prompts and matched random seeds. Across all three backbones, CAMR improves 4-step generation quality over competing baselines.

\end{document}